\documentclass{article}
\usepackage{microtype,graphicx,booktabs}
\usepackage{hyperref}

\usepackage[preprint]{icml2027}
\hypersetup{pdfsubject={Preprint}, pdfauthor={Yingming Mao, Siyuan Feng}}
\usepackage{amsmath,amssymb}
\usepackage{xcolor}

\definecolor{sea}{HTML}{006960}
\definecolor{coal}{HTML}{253D59}
\definecolor{rust}{HTML}{AA4223}
\newcommand{\key}[1]{\textcolor{sea}{\textbf{#1}}}
\newcommand{\bad}[1]{\textcolor{rust}{\textbf{#1}}}

\icmltitlerunning{Can Attention Spoil Recurrence?}

\begin{document}
\twocolumn[
\icmltitle{Can Attention Spoil Recurrence?\texorpdfstring{\\}{ }Testing What Hybrid Language Models Learn to Remember}
\begin{icmlauthorlist}
\icmlauthor{Yingming Mao}{xjtu,sii}
\icmlauthor{Siyuan Feng}{sii}
\end{icmlauthorlist}
\icmlaffiliation{xjtu}{Xi'an Jiaotong University}
\icmlaffiliation{sii}{Shanghai Innovation Institute}
\icmlkeywords{Hybrid language models, recurrent memory, Gated DeltaNet, causal state intervention, long context}
\vskip 0.3in
]
\printAffiliationsAndNotice{}

\begin{abstract}
Hybrid language models interleave recurrent linear-attention layers with sparse softmax-attention layers, creating two competing routes to the past.
We ask whether reliable full attention \emph{spoils} recurrence during training by starving it of learning signal.
In a two-path squared-error model, an exact copy drives recurrent read weights exponentially to zero, whereas stochastically withholding the copy restores a positive optimal weight.
Causally testing this on frozen-attention Qwen3.5-9B with identical initialization and data order, full-attention adaptation collapses answer gradients into recurrence by $>3{,}500\times$ and leaves distant recall at $0/32$ under a local window, whereas local-window adaptation awakens $32/32$ donor-swappable recurrent recall—with adapting \texttt{in\_proj\_qkv} alone ($0.052\%$ of parameters) proving sufficient.
Awakened recall transfers zero-shot up to $3{,}000$ tokens and across Olmo-Hybrid, Granite-4.0-H, and Falcon-H1, while a separate GSM8K audit traces historical regressions largely to generation loops that end-of-turn supervision resolves.
\end{abstract}

\section{Introduction}
\label{sec:intro}
Imagine giving two assistants different confirmation numbers at the start of a call, then continuing both calls with the exact same 300 tokens of conversation. At the end, we keep the softmax attention cache and short convolution buffers from call~A, but transplant only the recurrent state matrices from call~B. Which number does the assistant read back?

This directional intervention separates three questions about hybrid recurrent--attention models~\citep{gdn,dao2024mamba2,qwen}: whether a network has capacity to encode a fact, whether it writes that fact into recurrent matrices, and whether downstream layers read it during generation. Accuracy drops under restricted attention cannot separate these steps, and zeroing states can disrupt generation for unrelated reasons. Transplanting a donor state makes a sharp directional prediction: if factual content rides inside recurrent matrices and is read, the answer must switch specifically to the donor's value.

We use \emph{spoiling} for a training-time hypothesis: when full softmax attention provides a reliable, low-noise shortcut~\citep{shortcut,starvation}, the gradient pushing recurrent layers to store distant facts collapses. This is distinct from capacity saturation among many concurrent bindings in a finite matrix~\citep{zoology,jelassi2024repeat}: a frozen hybrid may fail on a single distant fact due to spoiling, while an adapted model can recall single facts yet still hit capacity limits on dense multi-key retrieval.

We connect an analytical two-path model to matched-init training contrasts, white-box mechanistic diagnostics, cross-task/cross-family tests, and a termination audit. Our four contributions are:
\begin{enumerate}
  \item \textbf{Analytical motivation (\S\ref{sec:theory}).} Under squared-error gradient flow, an exact copy drives recurrent read weights and gate gradients exponentially to zero, whereas withholding the copy with probability $\pi{>}0$ smoothly restores $w^*{>}0$ ($m{>}0$) while adding conditional Bernoulli variance $\propto\pi(1-\pi)$.
  \item \textbf{Matched-init contrast and fixed-budget dynamics (\S\ref{sec:causal}).} Holding initialization, data order, and frozen attention identical within each seed on Qwen3.5-9B, \texttt{full} adaptation yields $0/32$ intact recall under $W{=}256$, while \texttt{local} reaches $32/32$ intact recall and donor switches. Seventeen fixed-budget runs ($\pi{\in}[0,1]$) are strictly bimodal ($0$--$4$ vs.\ $29$--$32/32$); extended-budget runs show budget/LR-schedule sensitivity while seed~2027 at $\pi{=}0.50$ remains at $0/32$ intact ($3/32$ donor matches).
  \item \textbf{Mechanistic diagnostics (\S\ref{sec:mech}).} On Qwen3.5-9B: (i) answer-CE gradients into recurrence collapse $>3{,}500\times$ along \texttt{full} (up to $4{,}377\times$ below counterfactual local-CE) with negative cosine ($-0.17$); (ii) $3{\times}3$ cross-swaps succeed only on \texttt{local}$\to$\texttt{local} ($32/32$ vs.\ $0/32$ intact, $1$--$2/32$ chance matches off-diagonal), paired with an exploratory FP16 dual-ridge probe ($10.94\%{\to}26.56\%$ in late GDN layers 21--30); and (iii) six GDN parameter-subset ablations show \texttt{in\_proj\_qkv} alone ($4.72\text{M}$, $0.052\%$ of 9B) suffices ($32/32$) while decay, gates, and \texttt{out\_proj} fail ($0/32$).
  \item \textbf{Transfer, limits, and GSM8K stopping (\S\ref{sec:free}--\ref{sec:transfer}).} Adapted models transfer zero-shot to cities, owners, and ports up to $3{,}000$ tokens and behaviorally to Olmo-Hybrid, Granite-4.0-H, and Falcon-H1 (regressions disclosed; \S\ref{sec:free} summarizes an archived free-gen/KV-override pilot). A separate historical multi-task GSM8K audit attributes $49/56$ regressions to 512-token loops; on full GSM8K ($n{=}1{,}319$), a 9B dialogue adapter with EOT supervision lifts natural EOS ($90.83\%$ vs.\ $88.32\%$, $p{=}0.00105$) while maintaining observed accuracy.
\end{enumerate}

\section{Competition Between Memory Paths}
\label{sec:theory}
\subsection{An exact-copy calculation}
To motivate why full attention can suppress recurrent learning, we analyze a stylized two-path squared-error model under unregularized gradient flow. Let $v\in\mathbb{R}^d$ be a unit target vector ($\|v\|{=}1$) and $Y(x)$ a noisy readout from recurrent memory controlled by a scalar gate $x\in[0,1]$. Assume $\mathbb{E}[Y(x)]=m(x)v$ and $\mathbb{E}\|Y(x)-m(x)v\|^2=V(x)$, with $m,V\in C^1([0,1])$ and $V(x)\ge v_0 > 0$. A second (attention) path supplies an exact copy $v$. Scalars $b,w$ weight the copy and recurrent paths, giving expected squared error
\begin{align}
  2L(b,w,x) &= \mathbb{E}\|bv + wY(x) - v\|^2 \nonumber \\
            &= (b - 1 + m(x)w)^2 + V(x)w^2.
  \label{eq:loss}
\end{align}
Here $V(x)$ captures interference from intervening writes or imperfect linear readout without assuming a specific filler distribution.

\paragraph{Proposition 1.}
\emph{Under unregularized gradient flow on $(b,w)$ for any gate trajectory $x(t)\in[0,1]$, $(b(t),w(t))$ converges exponentially to $(1,0)$, and the gate gradient $\partial_x L$ tends to zero.}

\paragraph{Proof.}
Let $z=(b-1,w)^\top$. The Hessian of $L$ with respect to $z$ is
\[
  H(x) = \begin{pmatrix} 1 & m(x) \\ m(x) & m(x)^2 + V(x) \end{pmatrix}.
\]
Its determinant is $V(x)\ge v_0$ and its trace $1+m(x)^2+V(x)$ is bounded above by a finite constant $M$ on $[0,1]$. Hence $\lambda_{\min}(H(x))\ge v_0/M$, and along gradient flow $\frac{d}{dt}\|z\|^2 = -2z^\top H(x)z \le -2(v_0/M)\|z\|^2$ uniformly in $x(t)$. Thus $\|z(t)\|\to 0$ exponentially, and $\partial_x L = (b-1+mw)wm' + \frac{1}{2}V'w^2 \to 0$. \hfill$\square$

Proposition~1 concerns reliance on the recurrent path, not the gate value itself: when the copy is exact and $w{=}0$, every gate value is equally optimal, leaving recurrent dynamics unguided.

\subsection{What happens when the copy is withheld?}
Suppose the exact copy is withheld independently with probability $\pi\in[0,1]$. For a fixed gate, the expected objective becomes
\begin{equation}
  2L_\pi(b,w) = (1-\pi)(b-1+mw)^2 + \pi(mw-1)^2 + Vw^2.
  \label{eq:masked_loss}
\end{equation}
For $\pi<1$, minimizing over $b$ gives $b^*=1-mw^*$ (at $\pi{=}1$, $b$ is absent and thus unidentifiable). Substituting yields
\begin{equation}
  w^* = \frac{\pi m}{V + \pi m^2}, \qquad 2L_\pi^* = \frac{\pi V}{V + \pi m^2}.
  \label{eq:wstar}
\end{equation}
Whenever alignment is positive ($m{>}0$), any $\pi{>}0$ yields $w^*{>}0$ and nonzero partials $\partial_m L_\pi^*, \partial_V L_\pi^*$. These partial derivatives provide a possible learning signal to the gate, though the resulting gate gradient $\propto m V' - 2 V m'$ can vanish when the two chain-rule contributions cancel. Because $w^*(\pi)$ varies smoothly with $\pi$, Eq.~\eqref{eq:wstar} predicts \emph{no} sharp critical threshold or phase transition. Under finite-horizon stochastic training with Bernoulli masking $Z{\sim}\mathrm{Bernoulli}(\pi)$, expected local updates shrink to $\pi T$ and (conditional on fixed weights and examples) mask sampling adds gradient covariance $\pi(1-\pi)(g_c-g_f)(g_c-g_f)^\top$ (peaking at $\pi{=}0.50$). Conversely, when interference noise $V$ is large, $w^*$ stays small even at $\pi{=}1$. We treat this calculation strictly as analytical motivation; our LLM experiments use cross-entropy, teacher-KL regularization, AdamW, gradient clipping, and low-rank adapters.

\section{Training and Causal Intervention Protocol}
\label{sec:protocol}
\paragraph{Backbone and parameter budget.}
We study Qwen3.5-4B and Qwen3.5-9B~\citep{qwen}, which interleave Gated DeltaNet (GDN) linear-recurrent blocks~\citep{gdn} with Grouped-Query Attention (GQA) layers at a 3:1 ratio (24 GDN and 8 GQA layers on 9B; fixed $49.5$\,MiB recurrent state comprising $48$\,MiB of FP32 state matrices plus $1.5$\,MiB of BF16 convolution buffers). Throughout all experiments, \textbf{all GQA attention and feed-forward weights remain strictly frozen}. In the matched-initialization Qwen3.5-9B suite, we train rank-16 LoRA adapters~\citep{lora} on GDN projections (plus optional vocabulary-head LoRA, ablated in \S\ref{sec:transfer}) and scalar decay parameters (\texttt{A\_log}, \texttt{dt\_bias}), totaling $18.2\text{M}$ trainable parameters with output-head LoRA ($0.20\%$ of 9B) or $14.18\text{M}$ with head frozen.

\paragraph{Synthetic dialogue construction and supervision.}
Each training episode is a synthetic customer-support call of length $420$, $520$, or $620$ tokens containing an early confirmation code, a PIN, and a corrected street address separated from final queries by neutral filler turns. Code prefixes, PIN prefixes, street names, and filler templates are strictly disjoint between training and evaluation splits. We supervise answer cross-entropy tokens and anchor context filler tokens with a forward-KL distillation term against the frozen full-attention teacher (adapters disabled, original gates restored) to limit general language drift under window $W$.

\paragraph{Matched-initialization training regimes.}
Let $L_f$ and $L_c$ denote answer cross-entropy under full attention and capped local window $W$. Sampling $Z{\sim}\mathrm{Bernoulli}(\pi)$ per microbatch gives $L_{\mathrm{sample}}=(1-Z)L_f+ZL_c$. To isolate attention restriction causally, we compare four regimes within each seed from the \textbf{same random initialization and data order} (180 optimizer steps, batch size 8): \texttt{full} ($\pi{=}0$), \texttt{mixed} ($\pi{=}0.65$, random $W\in\{96,128,192\}$), \texttt{mixed256} ($\pi{=}0.65$, fixed $W{=}256$), and \texttt{local} ($\pi{=}1.0$, fixed $W{=}256$), with optional end-of-turn (\texttt{-eot}) EOS supervision and optional frozen output head (\texttt{-frozen}).

\paragraph{Directional state-swap metrics and mechanistic probes.}
Each evaluation pair constructs two 600-token dialogues $A, B$ with distinct early confirmation codes ($a\neq b$) followed by an \textbf{identical 300-token suffix} (pushing the early fact strictly outside $W{=}256$), plus a sham dialogue $C$ carrying $a$ in a different early background. Under both $W{=}256$ and $W{=}\text{None}$, we test intact $A$, intact $B$, \textbf{swap} ($A$'s KV/convs + $B$'s 24 GDN matrices), \textbf{sham} ($A$'s KV + $C$'s GDN matrices), and \textbf{zero} ($A$'s KV + zeroed GDN matrices). Throughout, we distinguish \emph{unconditional donor matches} $P(\hat y_{\mathrm{swap}}{=}b)$ (which can occur by chance even at $0/32$ intact accuracy) from \emph{conditional causal switches} $P(\hat y_{\mathrm{swap}}{=}b\mid A,B\text{ intact correct})$, the \emph{strict joint causal rate} (both intact correct, swap chooses $b$, and sham retains $a$), and logged generated-prefix correctness (\texttt{prefix\_correct}). In \S\ref{sec:mech}, we combine state swaps with CE-only gradient probing, $3{\times}3$ cross-checkpoint transplantation plus an exploratory dual-ridge probe on FP16 GDN states, and six GDN parameter-subset ablations (details in Appendix~\ref{app:mech_protocols}).

\section{Matched-Init Causal Contrast and Fixed-Budget Dynamics}
\label{sec:causal}
\begin{figure*}[t]
\centering
\includegraphics[width=\textwidth]{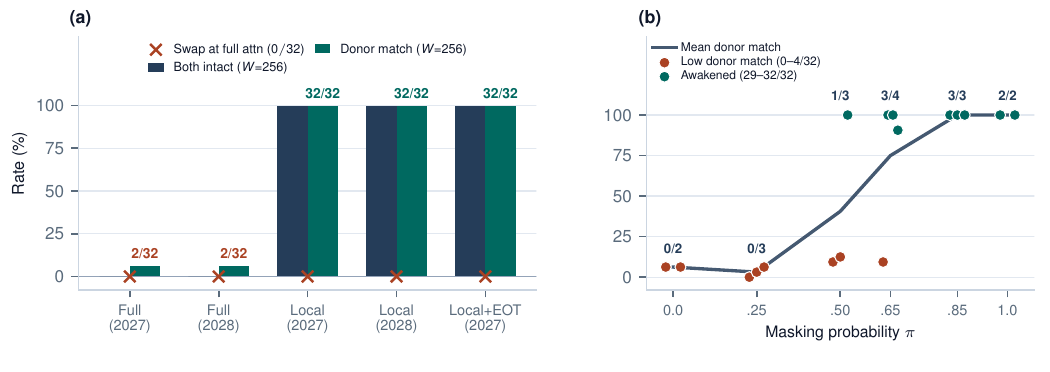}
\caption{\textbf{Matched-initialization causal contrast and fixed-budget 17-run $\pi$-sweep on Qwen3.5-9B.} (a) Holding initialization and data order identical within each seed ($n{=}32$ pairs), \texttt{full} fails under $W{=}256$ ($0/32$ intact, $2/32$ chance donor matches), while \texttt{local} and \texttt{local-eot} reach $32/32$ intact and donor switches ($0/32$ under full attention, plotted at $0\%$). (b) Seventeen 180-step runs across $\pi{\in}[0,1]$ ($W{=}256$) show strictly bimodal outcomes ($0$--$4/32$ vs.\ $29$--$32/32$, zero intermediate runs; fractions denote awakened seeds; budget/schedule controls in Fig.~\ref{fig:mech}b).}
\label{fig:causal_phase}
\end{figure*}

\begin{table}[t]
\centering
\caption{\textbf{Matched-init causal contrast on Qwen3.5-9B ($n{=}32$ pairs, $W{=}256$).} Same init and data order per seed. \emph{Both}: intact $A,B$ correct; \emph{Match$\to b$}: unconditional donor matches (coincidental at $0/32$ intact); \emph{Sham}: retains $a$. Under $W{=}\text{None}$, all arms reach $32/32$ intact and $0$--$1/32$ matches. Sanitized JSONLs verify \texttt{mixed256} and \S\ref{sec:mech}'s frozen-head+EOT replication; remaining rows are historical archived summaries (raw paired logs unavailable; Appendix~\ref{app:repro}).}
\label{tab:same_init}
\scriptsize
\setlength{\tabcolsep}{3.0pt}
\begin{tabular*}{\linewidth}{@{\extracolsep{\fill}}llrrrr@{}}
\toprule
Seed & Regime ($W{=}256$) & Both & Match$\to b$ & Sham$\to a$ & EOS \\
\midrule
2027 & \texttt{full} ($\pi{=}0$) & 0/32 & 2/32 & 2/32 & 0/32 \\
2027 & \texttt{mixed} ($\pi{=}0.65$) & 0/32 & 2/32 & 3/32 & 0/32 \\
2027 & \texttt{mixed256} ($\pi{=}0.65$) & 1/32 & 3/32 & 3/32 & 0/32 \\
2027 & \texttt{local} ($\pi{=}1.0$) & \key{32/32} & \key{32/32} & \key{32/32} & 0/32 \\
2027 & \texttt{local-eot} & \key{32/32} & \key{32/32} & \key{32/32} & \key{32/32} \\
2027 & \texttt{local-frozen-eot} & \key{32/32} & \key{32/32} & \key{32/32} & \key{32/32} \\
\midrule
2028 & \texttt{full} ($\pi{=}0$) & 0/32 & 2/32 & 2/32 & 0/32 \\
2028 & \texttt{mixed} ($\pi{=}0.65$) & \key{32/32} & \key{32/32} & \key{32/32} & 0/32 \\
2028 & \texttt{mixed256} ($\pi{=}0.65$) & \key{32/32} & \key{32/32} & \key{32/32} & 0/32 \\
2028 & \texttt{local} ($\pi{=}1.0$) & \key{32/32} & \key{32/32} & \key{32/32} & 0/32 \\
\bottomrule
\end{tabular*}
\end{table}

Table~\ref{tab:same_init} and Figure~\ref{fig:causal_phase} present the matched-initialization contrast on Qwen3.5-9B.

\paragraph{Full attention suppresses recurrent learning.}
From the same initialization, trainable parameters, and token stream within each seed, full-attention training (\texttt{full}) fails under $W{=}256$: intact pair accuracy is $0/32$ and unconditional donor matches sit at 16-way chance ($2/32$). Local-window training (\texttt{local}, \texttt{local-eot}, \texttt{local-frozen-eot}) achieves \textbf{32/32 intact accuracy, 32/32 donor-following swaps, and 32/32 sham retention} (independently replicated with sanitized JSONLs under frozen head + EOT in \S\ref{sec:mech}). Restoring full attention at test time ($W{=}\text{None}$) drops donor matches back to $0$--$1/32$ while preserving $32/32$ intact accuracy, showing that the model retains intact attention while gaining a conditional recurrent fallback. Consistent outcomes hold on Qwen3.5-4B ($32/32$ donor matches across sampled and two-pass controls) and on 2,400-token dialogues where the early code exceeds the 8-layer attention-only reach ($8{\times}(256{-}1){=}2{,}040$ tokens; Appendix Table~\ref{tab:dialogue_app}).

\paragraph{Bimodal outcomes across 17 fixed-budget runs.}
Sweeping $\pi{\in}\{0,0.25,0.50,0.65,0.85,1.0\}$ under fixed $W{=}256$ and 180 steps across $17$ runs (Figure~\ref{fig:causal_phase}b; Appendix Table~\ref{tab:pi_sweep_app}; $13/17$ from sanitized JSONLs, four $\pi{\in}\{0,1\}$ endpoints from historical summaries with raw logs unavailable) yields strictly bimodal outcomes: $0/5$ awaken at $\pi{\le}0.25$ ($0$--$2/32$ donor matches), $1/3$ at $\pi{=}0.50$ ($3,4$ vs.\ $32/32$), $3/4$ at $\pi{=}0.65$ ($3$ vs.\ $29$--$32/32$), and $5/5$ at $\pi{\ge}0.85$ ($32/32$). No sampled run lands between $5/32$ and $28/32$. Because the sample per $\pi$ is small and reuses seeds (even five independent successes yield a two-sided 95\% Clopper--Pearson lower bound of $47.8\%$), these data establish bimodal fixed-budget behavior rather than an asymptotic phase transition or deterministic guarantee. Moreover, forced-choice recovery does not guarantee free-prefix accuracy: awakened \texttt{2030\_mixed256} ($25/32$ intact, $29/32$ donor match) scores $0/32$ on \texttt{prefix\_correct} and $0/32$ on EOS (vs.\ $31/32$ and $23/32$ \texttt{prefix\_correct} on seeds 2028/2029).

\section{Mechanistic Dissection of Attention Spoiling}
\label{sec:mech}
To examine how attention restriction alters optimization and recurrent representations on Qwen3.5-9B, we run four targeted diagnostics: CE gradient probing (\texttt{W1-A}), $3{\times}3$ cross-checkpoint swaps plus an exploratory dual-ridge probe (\texttt{W1-B}), extended-budget/schedule controls (\texttt{W2}), and six GDN parameter-subset ablations (\texttt{W4}) (Figure~\ref{fig:mech}, Table~\ref{tab:cross_probe}; full data in Appendix~\ref{app:mech_protocols}).

\begin{figure*}[t]
\centering
\includegraphics[width=\textwidth]{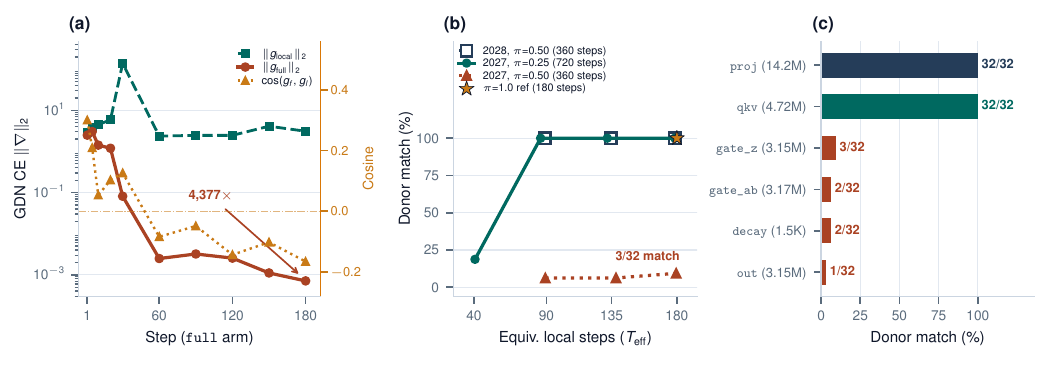}
\caption{\textbf{Mechanistic diagnostics on Qwen3.5-9B (seeds 2027--2028).} (a) \emph{Observed CE gradient collapse (\texttt{W1-A}, seed 2027)}: along \texttt{full}, single-microbatch answer-CE norms $\|g_{\mathrm{full}}\|_2$ fall $>3{,}500\times$ ($2.49{\to}7.09{\times}10^{-4}$), up to $4{,}377\times$ below counterfactual $\|g_{\mathrm{local}}\|_2$ (step-30 early-band spike: $138.8$), while $\cos(g_{\mathrm{full}},g_{\mathrm{local}})$ turns negative ($+0.30{\to}-0.17$). (b) \emph{Extended-budget/schedule runs (\texttt{W2}, seeds 2027--2028)}: extending $\pi{=}0.25$ (720 steps) and seed~2028 $\pi{=}0.50$ (360 steps) reaches $32/32$, whereas seed~2027 $\pi{=}0.50$ stays at $0/32$ intact ($3/32$ match) at $T_{\mathrm{eff}}{=}179.5$. (c) \emph{Six GDN parameter-subset ablations (\texttt{W4}, seed 2027)}: \texttt{in\_proj\_qkv} alone ($4.72\text{M}$, $0.052\%$ of 9B) and \texttt{proj\_only} ($14.18\text{M}$) reach $32/32$, while \texttt{out\_proj}, \texttt{gate\_ab}, \texttt{gate\_z}, and \texttt{decay} stay at $0/32$ intact ($1$--$3/32$ match).}
\label{fig:mech}
\end{figure*}

\paragraph{Observed gradient collapse along the \texttt{full} trajectory (\texttt{W1-A}).}
Replicating matched-init training on Qwen3.5-9B (seed~2027, frozen output head, EOT on, $14.18\text{M}$ GDN params), \texttt{full} scores $0/32$ intact ($2/32$ coincidental donor matches: candidate~0 is selected on all 32 pairs, yielding \textbf{0/32 genuine causal switches}), whereas \texttt{local} scores $32/32$ intact, $32/32$ genuine switches, $32/32$ sham, $32/32$ EOS, and $26/32$ \texttt{prefix\_correct}. At 10 checkpoints (microbatch $k{=}0$, distinct examples per step), we compare exact answer-CE GDN gradients $g_{\mathrm{full}}{=}\nabla_{\theta_{\mathrm{GDN}}}L_{\mathrm{CE}}(W{=}\text{None})$ and counterfactual $g_{\mathrm{local}}{=}\nabla_{\theta_{\mathrm{GDN}}}L_{\mathrm{CE}}(W{=}256)$ at identical weights (Figure~\ref{fig:mech}a; Appendix Table~\ref{tab:grad_app}). Along \texttt{full}, $\mathrm{CE}_{\mathrm{full}}$ falls from $0.745{\to}3{\times}10^{-5}$ and $\|g_{\mathrm{full}}\|_2$ drops \textbf{$3{,}515\times$ ($2.492{\to}7.09{\times}10^{-4}$)}, while counterfactual $\|g_{\mathrm{local}}\|_2$ remains $2.36$--$4.11$ across steps 60--180 ($769\times$--$4{,}377\times$ larger; step-180 component ratios: $4{,}282\times$ QKV, $4{,}726\times$ output proj., $8{,}056\times$ decay), aside from a step-30 early-band spike ($138.77$). Meanwhile, 4-microbatch total CE+KL step norms remain $0.57$--$3.19$, and $\cos(g_{\mathrm{full}},g_{\mathrm{local}})$ is negative at steps 60--180 ($-0.166$ to $-0.049$). We treat this as an observed single-seed training-dynamics signature, not proof of mixed-run gradient cancellation: mixed-run gradients were not measured, and at step 180 of \texttt{full}, the opposing projection is tiny ($\langle g_f,g_l\rangle/\|g_l\|^2{\approx}-3.79{\times}10^{-5}$, or $0.0038\%$). Grouping the 24 GDN layers (skipping attention layers) into 8-layer bands---\textbf{early 0--9}, \textbf{middle 10--20}, and \textbf{late 21--30}---local-CE gradients along \texttt{local} shift to the late band in \textbf{5 of 6 checkpoints from step 30 onward} (peaking at L26/L28; at step 150, middle $2.188$ slightly exceeds late $2.013$, peak L18).

\begin{table}[t]
\centering
\caption{\textbf{Write-vs-read compatibility and exploratory probe on Qwen3.5-9B ($W{=}256$).} \emph{Top:} $3{\times}3$ cross-checkpoint swaps ($n{=}32$; \emph{Both / Match / Sham}); all six off-diagonal cells yield $0/32$ intact, $1$--$2/32$ chance matches. \emph{Bottom:} exploratory 16-way full-dim dual-ridge probe on FP16 states ($128$ train / $64$ test; chance $6.25\%$; best of 5 $\lambda$ on test set; 8-layer GDN bands skipping attention); paired McNemar for \texttt{local} vs.\ \texttt{base}/\texttt{full} spans $[0.002,0.064]$ (exploratory).}
\label{tab:cross_probe}
\scriptsize
\setlength{\tabcolsep}{3.0pt}
\begin{tabular*}{\linewidth}{@{\extracolsep{\fill}}lccc@{}}
\toprule
\multicolumn{4}{c}{\emph{(a) $3{\times}3$ Cross-Checkpoint Write $\to$ Read Swap (Both / Match$\to b$ / Sham$\to a$)}} \\
\midrule
Writer $\backslash$ Reader & \texttt{base} & \texttt{full} & \texttt{local} \\
\midrule
\texttt{base} write & 0 / 2 / 2 & 0 / 2 / 2 & 0 / 1 / 4 \\
\texttt{full} write & 0 / 2 / 2 & 0 / 2 / 2 & 0 / 1 / 4 \\
\texttt{local} write & 0 / 2 / 2 & 0 / 2 / 2 & \key{32 / 32 / 32} \\
\midrule
\multicolumn{4}{c}{\emph{(b) Exploratory 16-Way Dual-Ridge Probe on FP16 GDN States (\% acc.)}} \\
\midrule
State Writer (GDN Band) & Early (L0--9) & Mid (L10--20) & Late (L21--30) / All \\
\midrule
\texttt{base} & 6.25 & 9.38 & 10.94 / 7.81 \\
\texttt{full} & 6.25 & 9.38 & 10.94 / 7.81 \\
\texttt{local} & 6.25 & 14.06 & \key{26.56} / 9.38 \\
\bottomrule
\end{tabular*}
\end{table}

\paragraph{Write--read compatibility and exploratory linear probe (\texttt{W1-B}).}
We next test cross-checkpoint state compatibility across \texttt{base}, \texttt{full} (from \texttt{W1-A}), and saved \texttt{2027\_local-frozen-eot} ($n{=}32$ pairs, $W{=}256$; Table~\ref{tab:cross_probe}a). All six off-diagonal combinations yield \textbf{0/32 both intact and 1--2/32 chance donor matches}, whereas \texttt{local}$\to$\texttt{local} achieves $32/32$. While this supports checkpoint-specific write--read compatibility, cross-swap failure alone also admits scale/basis mismatch or downstream convolution/KV interactions. We therefore ran an \textbf{exploratory} full-dimensional dual-ridge 16-way probe on FP16-converted GDN states ($128$ train / $64$ test dialogues; best of 5 $\lambda$ values on the test set; Table~\ref{tab:cross_probe}b). Across all bands, \texttt{full} matches \texttt{base} ($6.25\%/9.38\%/10.94\%/7.81\%$; late $7/64$, binomial $p{=}0.104$ vs.\ $1/16$ chance), detecting no additional linearly decodable signal (though aggregate equality cannot rule out nonlinear or weak encoding). By contrast, \texttt{local} reaches \textbf{$26.56\%$ ($17/64$)} in late GDN layers 21--30 (unadjusted binomial $p{=}2.7{\times}10^{-7}$ vs.\ chance), aligning qualitatively with the late-layer gradient focus in \texttt{W1-A}. Because $\lambda$ was selected on the test set and per-example predictions were not archived, a valid paired McNemar test between \texttt{local} ($17/64$) and \texttt{base}/\texttt{full} ($7/64$) could span $p\in[0.002,0.064]$ depending on overlap; we therefore report this probe strictly as exploratory rather than statistically significant at $\alpha{=}0.05$.

\paragraph{Budget and optimization-schedule sensitivity (\texttt{W2}).}
Under a fixed 180-step budget, lower $\pi$ receives fewer local microbatches ($T_{\mathrm{eff}}{=}\text{local\_micro}/4$). Extending three previously failed runs to match $T_{\mathrm{eff}}{\approx}180$---\texttt{2027} at $\pi{=}0.25$ for $720$ steps ($T_{\mathrm{eff}}{=}178.5$), and \texttt{2027}/\texttt{2028} at $\pi{=}0.50$ for $360$ steps ($T_{\mathrm{eff}}{=}179.5/178.5$; Figure~\ref{fig:mech}b, Appendix Table~\ref{tab:budget_app})---reveals strong budget and optimization-schedule sensitivity. Extending total steps rescues \texttt{2027} at $\pi{=}0.25$ (reaching $16/16$ by step 360, $T_{\mathrm{eff}}{=}86$, and $32/32$ at step 720) and \texttt{2028} at $\pi{=}0.50$ (already $16/16$ at step 180, $32/32$ at step 360). Because extending total steps simultaneously alters the stretched cosine LR schedule, full-attention update count, and AdamW moments (and $T_{\mathrm{eff}}$ is an exposure proxy rather than identical local-only updates), \texttt{2028}'s early step-180 recovery directly demonstrates LR-schedule sensitivity. Yet \texttt{2027} at $\pi{=}0.50$ stays at \textbf{$0/16$ intact and $1/16$ donor match at steps 180 and 270, and $0/32$ intact and $3/32$ donor match at step 360}. We frame seed-sensitive stochastic trapping under intermediate masking as an open \emph{hypothesis} motivating future deterministic-interleaving and fixed-LR controls.

\paragraph{Six GDN parameter-subset ablations (\texttt{W4}).}
Holding attention, output head, and EOT fixed on seed~2027 ($\pi{=}1.0$), we evaluate six overlapping GDN parameter subsets (Figure~\ref{fig:mech}c; Appendix Table~\ref{tab:subspace_app}): scalar decay (\texttt{A\_log}, \texttt{dt\_bias}: $1{,}536$ params), all projections with decay frozen (\texttt{proj\_only}: $14.18\text{M}$), and its four constituent projection modules---\texttt{in\_proj\_qkv} ($4.72\text{M}$, $0.052\%$ of 9B), \texttt{out\_proj} ($3.15\text{M}$), \texttt{in\_proj\_a/b} ($3.17\text{M}$), and \texttt{in\_proj\_z} ($3.15\text{M}$). On this seed, \textbf{adapting \texttt{in\_proj\_qkv} alone suffices} to reach $32/32$ forced-choice intact, donor switch, sham, and EOS (with $24/32$ \texttt{prefix\_correct}, vs.\ $31/32$ for \texttt{proj\_only} and $26/32$ for \texttt{all\_gdn}), whereas each other individual subset stays at $0/32$ intact ($1$--$3/32$ chance donor matches). Because \texttt{in\_proj\_qkv} jointly parameterizes delta-rule write keys/values ($k_t,v_t$) and read queries ($q_t$), this points to key--value--query alignment as a sufficient lever; testing necessity (all GDN except QKV), Q-vs-K-vs-V separation, equalized parameter budgets, and multi-seed replication remains open work.

\section{Free Generation and Evidence-vs-State Conflict}
\label{sec:free}
Forced-choice ranking over 16 candidates sharing the prefix ``K'' can overstate free-form recall (as seen in the \texttt{prefix\_correct} gaps in \S\ref{sec:causal}--\ref{sec:mech}). In a historical archived paired-suite pilot (raw prediction logs unavailable; Appendix~\ref{app:repro}), we evaluated 30 dialogue pairs using six unseen leading letters (\texttt{K, M, R, T, V, X}, five pairs each, absent from training prefixes) with no candidate list under greedy 4-token free generation graded by exact string match.

\begin{table}[t]
\centering
\caption{\textbf{Free 4-token generation and evidence-vs-state conflict ($n{=}30$ unseen-prefix pairs, $W{=}256$).} \emph{Swap (both)}: donor-following rate conditioned on both $A$ and $B$ freely generated correctly. \emph{KV$\succ$State}: rate at which re-injecting a 64-token KV page from the opposite dialogue overrides the intact recurrent state. Historical archived summary (raw paired-suite logs unavailable; Appendix~\ref{app:repro}).}
\label{tab:free_conflict}
\scriptsize
\setlength{\tabcolsep}{2.2pt}
\begin{tabular*}{\linewidth}{@{\extracolsep{\fill}}lrrrrrr@{}}
\toprule
Model ($W{=}256$) & $A$ ok & $B$ ok & Zero & Swap (both) & $A_{\text{KV}}{\succ}B_{\text{st}}$ & $B_{\text{KV}}{\succ}A_{\text{st}}$ \\
\midrule
Frozen base & 0/30 & 0/30 & 0/30 & --- & 30/30 & 30/30 \\
\texttt{2027\_local} & \key{28/30} & 25/30 & 0/30 & \key{23/23} & 30/30 & 30/30 \\
\texttt{2028\_local} & \key{27/30} & 27/30 & 0/30 & \key{24/24} & 30/30 & 30/30 \\
\bottomrule
\end{tabular*}
\end{table}

Table~\ref{tab:free_conflict} highlights two behaviors. First, without any candidate list, frozen base generates $0/30$ codes correctly under $W{=}256$, whereas \texttt{2027\_local} and \texttt{2028\_local} freely generate $28/30$ and $27/30$ exact codes (dropping to $0/30$ when GDN states are zeroed) and switch to the donor state on $100\%$ of both-correct pairs ($23/23$ and $24/24$).

Second, we test \textbf{evidence-vs-state conflict}: keeping dialogue $A$'s intact recurrent state untouched, we re-inject the 64-token pre-RoPE KV page containing $B$'s code into the attention window (and symmetrically $A$'s KV page onto $B$'s state). In \textbf{30/30 cases in both directions} for both seeds, exact KV evidence overrides the conflicting recurrent state, so awakened recurrence acts as a conditional fallback when distant KV pages are evicted without blocking verbatim retrieved evidence.

\section{Cross-Task, Horizon, and Cross-Family Transfer}
\label{sec:extrap}
To test whether local-window adaptation generalizes beyond the synthetic customer-support dialogue split (confirmation codes, PINs, and corrected addresses; \S\ref{sec:protocol}), we evaluate those exact checkpoints---with zero additional training---on three unseen natural-fact tasks (24 paired swap cases each, 12 candidates per task, identical 300-token suffixes): \textbf{Datacenter City}, \textbf{Project Owner}, and \textbf{4-Digit Service Port}. We further test the unseen port task at total context lengths $L{=}1{,}500$ and $L{=}3{,}000$ tokens (each length drawn with a separate RNG seed).

\begin{figure*}[t]
\centering
\includegraphics[width=\textwidth]{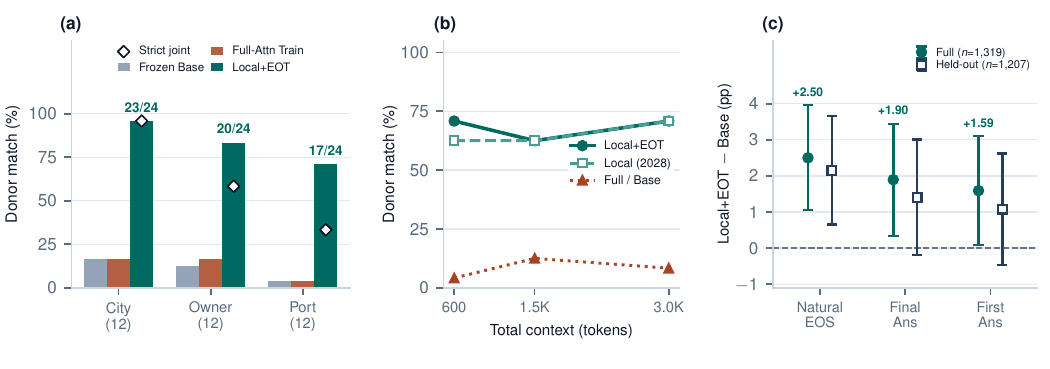}
\caption{\textbf{Zero-shot cross-task transfer, horizon port runs, and paired GSM8K differences on Qwen3.5-9B.} (a) Synthetic-dialogue checkpoints (\S\ref{sec:protocol}) transfer zero-shot to unseen cities, owners, and 4-digit ports under $W{=}256$ (bars: donor matches; diamonds: strict joint causal rate $23,14,8/24$). (b) Unseen port donor matches at total lengths $600, 1{,}500, 3{,}000$ (distinct seeds/length; strict joint $8,10,11/24$). (c) Paired diffs (\texttt{2027\_local-eot} $-$ Base, pp, 95\% Wald CIs) on full ($n{=}1{,}319$) and held-out ($n{=}1{,}207$, excl.\ \#1--112) GSM8K: natural EOS improves on both ($+2.50$\,pp, $p{=}0.00105$; $+2.15$\,pp, $p{=}0.0067$), while held-out final accuracy ($+1.41$\,pp, $p{=}0.104$) crosses zero.}
\label{fig:extrap}
\end{figure*}

\begin{table}[t]
\centering
\caption{\textbf{Zero-shot cross-task natural-fact and horizon state-swap ($n{=}24$ pairs each, $W{=}256$).} Checkpoints trained on the synthetic dialogue split (\S\ref{sec:protocol}). Entries show \emph{Both intact / Donor match / Sham}. Strict joint causal rates (\emph{both + match + sham}) for \texttt{2027\_local-eot}: City $23/24$, Owner $14/24$, Port $8/24$, Port-1500 $10/24$, Port-3000 $11/24$ ($0/24$ on Base/\texttt{full}).}
\label{tab:crosstask}
\scriptsize
\setlength{\tabcolsep}{2.0pt}
\begin{tabular*}{\linewidth}{@{\extracolsep{\fill}}lccccc@{}}
\toprule
 & \multicolumn{3}{c}{Cross-task ($L{=}600$)} & \multicolumn{2}{c}{Port horizon} \\
\cmidrule(lr){2-4}\cmidrule(lr){5-6}
Checkpoint & City & Owner & Port & $L{=}1500$ & $L{=}3000$ \\
\midrule
Base & 1/4/5 & 0/3/5 & 0/1/2 & 0/3/3 & 0/2/0 \\
\texttt{2027\_full} & 1/4/5 & 0/4/5 & 0/1/3 & 0/3/3 & 0/2/0 \\
\texttt{2027\_local-eot} & \key{23/23/24} & \key{17/20/19} & \key{11/17/12} & \key{12/15/19} & \key{13/17/19} \\
\texttt{2028\_local} & \key{23/23/24} & \key{14/17/18} & \key{6/15/10} & \key{8/15/17} & \key{12/17/19} \\
\bottomrule
\end{tabular*}
\end{table}

Table~\ref{tab:crosstask} and Figure~\ref{fig:extrap}(a--b) argue against narrow template memorization while highlighting an important metric qualification. Both frozen base and \texttt{2027\_full} fail across all three unseen tasks ($0$--$1/24$ intact, $0/24$ strict joint). By contrast, \texttt{2027\_local-eot} achieves \textbf{23/24 strict joint causal transfer on cities} ($23/24$ intact/donor, $24/24$ sham), \textbf{14/24 strict joint on owners} ($20/24$ donor matches), and \textbf{8/24 strict joint on 4-digit ports} ($17/24$ donor matches), with seed~2028 replicating the ordering (strict joint $23, 11, 6/24$). On the unseen port task across total context lengths $600$, $1{,}500$, and $3{,}000$ tokens, donor matches ($15$--$17/24$) and strict joint rates ($8,10,11/24$) remain comparable; because each horizon uses a different RNG seed and $L$ measures total context length rather than exact fact-to-query distance, we treat this as sustained transfer rather than proof of zero length decay.

\paragraph{Cross-family behavioral transfer and disclosed regressions.}
To test behavioral transfer beyond Qwen3.5, we evaluate three production hybrid families under frozen attention (\texttt{n\_attn\_trainable=0}; Table~\ref{tab:cross_family}): AllenAI \textbf{Olmo-Hybrid-7B}~\citep{olmohybrid} (24:8 GDN+Attn), IBM \textbf{Granite-4.0-H-Micro}~\citep{granite4} (36:4 serial Mamba-2+Attn; \citealp{dao2024mamba2}), and TII \textbf{Falcon-H1-3B}~\citep{falconh1} (32:32 parallel Mamba-2+Attn). Because these external runs use a heterogeneous protocol---LoRA rank~32 on recurrent layers \emph{with the output head trained}, an $\approx 70/30$ dialogue and synthetic passkey/overwrite mix, free-generation normalized substring grading, $\ge 320$-token shared suffixes, and six 1,024-token \textbf{WikiText-103} test segments for perplexity---they test \emph{behavioral transfer under heterogeneous recipes} rather than an identical mechanistic replication. All three frozen models score $0\%$ on $W{=}256$ street and code recall. After adaptation, Olmo-Hybrid-7B reaches $100\%$ street/code recall at $L{=}600$, $91.7\%/100\%$ at $L{=}2{,}400$, and $100\%$ donor swaps ($0\%$ on reset). Both Mamba-2 hybrids awaken street recall at $L{=}600$ and $L{=}2{,}400$ ($65.6\%/62.5\%$ on Granite; $56.3\%/45.8\%$ on Falcon; $0\%$ on reset) with $75.0\%$ and $50.0\%$ donor swaps ($0\%$ on codes) while maintaining or lowering full-attention WikiText-103 perplexity. Crucially, however, \textbf{all three external runs exhibit task-specific regressions}: $W{=}256$ PIN recall drops to $0\%$ on Olmo ($50.0\%{\to}0\%$), Granite ($59.4\%{\to}0\%$), and Falcon ($3.1\%{\to}0\%$); full-attention code recall drops on Granite ($28.1\%{\to}12.5\%$) and Falcon ($100\%{\to}53.1\%$; Olmo rises $3.1\%{\to}100\%$); and all three score $0\%$ on capped RULER probes. Local-window adaptation thus transfers across GDN and Mamba-2 families, yet introduces interference on untrained probes without multi-task balancing.

\begin{table}[t]
\centering
\caption{\textbf{Cross-family behavioral transfer across four hybrids ($W{=}256$, frozen attention; heterogeneous external protocol).} \emph{Froz.}: frozen street recall; \emph{600/2.4K}: adapted street recall ($0\%$ on reset for external families; Qwen 9B retains $4/32$ at 600, $4/24$ at 2.4K); \emph{Swap}: donor rate ($n{=}24$ code Qwen; $n{=}32$ C/S external); \emph{PPL}: full-attn perplexity (Prose2K Qwen; \textbf{WikiText-103}, six 1K segments, external; frozen$\to$adapted). External regressions: $W{=}256$ PIN$\to 0\%$ (all three); full-code drops on Granite ($28.1{\to}12.5\%$) and Falcon ($100{\to}53.1\%$); capped RULER $0\%$.}
\label{tab:cross_family}
\scriptsize
\setlength{\tabcolsep}{1.8pt}
\begin{tabular*}{\linewidth}{@{\extracolsep{\fill}}llccccc@{}}
\toprule
Model & Mixer & Froz. & 600 & 2.4K & Swap (C/S) & PPL \\
\midrule
Qwen3.5-9B & GDN & 9.4\% & \key{100} & 83.3 & \key{100}/--- & 5.9$\to$5.9 \\
Olmo-Hybrid-7B & GDN & 0\% & \key{100} & \key{91.7} & \key{100/100} & 11.4$\to$11.6 \\
Granite-4.0-H & Mamba2 & 0\% & 65.6 & 62.5 & 0/\key{75.0} & 13.5$\to$13.2 \\
Falcon-H1-3B & P-M2 & 0\% & 56.3 & 45.8 & 0/\key{50.0} & 11.3$\to$10.8 \\
\bottomrule
\end{tabular*}
\end{table}

\section{Transfer Limits and GSM8K Termination Preservation}
\label{sec:transfer}
\paragraph{Practical transfer limits under finite recurrent state.}
To probe broader long-context transfer, we audit a multi-task rank-32 adapter suite on Qwen3.5-4B and 9B across 206 displayed hash-matched prompts per scale (from an 874-prompt non-perplexity suite; Table~\ref{tab:transfer}), spanning custom RULER-style variable-overwrite tracking~\citep{ruler}, passkey, four-key retrieval, NoLiMa~\citep{nolima}, and LongMemEval~\citep{wu2025longmemeval} (oracle sessions, character truncation, normalized answer containment; \emph{Reset} zeroes recurrent and conv states before the final 32 tokens). Under $W{=}256$, adaptation strongly lifts 4K tracking ($0{\to}18/32$ on 4B; $0{\to}20/32$ on 9B; $0$ on reset) and improves 16K tracking ($0{\to}7/16$ on 4B). Individual LongMemEval gains are positive but modest with small-sample uncertainty (e.g., 4B SSU $3{\to}8/40$, exact paired $p{=}0.0625$; 9B KU $1{\to}3/40$, $p{=}0.50$; reaching $12/40$ and $7/40$ at $W{=}512$). Meanwhile, dense multi-key retrieval (\emph{Four keys 4K}, $0/32$) and 32K passkey ($1/16$) remain near zero under $W{=}256$, illustrating practical interference limits of this adapter budget (not proving an information-theoretic ceiling).

\begin{table}[t]
\centering
\caption{\textbf{Broader hash-matched transfer (4B and 9B, 206 displayed prompts/scale from an 874-prompt suite).} F: frozen, A: multi-task rank-32 adapted, Reset: zeroes recurrent + conv states before the final 32 tokens at A-256. Tracking uses custom RULER-style overwrites; LME uses oracle sessions with normalized containment.}
\label{tab:transfer}
\scriptsize
\setlength{\tabcolsep}{2.2pt}
\begin{tabular*}{\linewidth}{@{\extracolsep{\fill}}llrrrrrr@{}}
\toprule
Scale & Task ($n$) & F-full & F-256 & A-full & A-256 & A-512 & Reset \\
\midrule
4B & Tracking 4K (32) & 17 & 0 & 32 & \key{18} & 17 & 0 \\
 & Tracking 16K (16) & 11 & 0 & 16 & \key{7} & 6 & 0 \\
 & Passkey 32K (16) & 16 & 0 & 16 & 1 & 2 & 0 \\
 & Four keys 4K (32) & 32 & 0 & 32 & 0 & 0 & 0 \\
 & NoLiMa 16K (30) & 6 & 0 & 23 & 4 & 6 & 0 \\
 & LME SSU / KU (40) & 33/24 & 3/0 & 30/24 & 8/4 & 12/7 & 5/4 \\
\midrule
9B & Tracking 4K (32) & 28 & 0 & 32 & \key{20} & 20 & 0 \\
 & Tracking 16K (16) & 12 & 0 & 16 & 3 & 7 & 0 \\
 & Passkey 32K (16) & 16 & 0 & 16 & 1 & 0 & 0 \\
 & Four keys 4K (32) & 32 & 0 & 29 & 0 & 0 & 0 \\
 & NoLiMa 16K (30) & 14 & 0 & 25 & 2 & 0 & 0 \\
 & LME SSU / KU (40) & 33/28 & 2/1 & 34/29 & 11/3 & 12/7 & 6/2 \\
\bottomrule
\end{tabular*}
\end{table}

\paragraph{Forensic GSM8K truncation audit ($49/56$ looping failures).}
In the multi-task suite on 80 GSM8K~\citep{gsm} problems under full attention, final-number accuracy appeared to drop sharply after adaptation: $72{\to}40$ on 4B and $70{\to}55$ on 9B ($56$ regressions combined). Inspecting all $160$ raw adapted completions revealed that \textbf{100\% ($80/80$ per scale) hit the 512-token truncation limit}, whereas frozen base stopped naturally on $75/80$ (4B) and $71/80$ (9B). Extracting the \emph{first complete} \texttt{\#\#\#\#} answer before looping showed that \textbf{49 of the 56 failing cases ($30/35$ on 4B, $19/21$ on 9B) had already emitted the exact right answer} ($71/80$ on 4B, $76/80$ on 9B) before repeating to truncation.

\begin{table}[t]
\centering
\caption{\textbf{Output-head $\times$ EOT control and GSM8K items \#81--112 ($n{=}32$, Qwen3.5-9B, seed 2027).} EOT restores $32/32$ stopping without hurting swap. The six frozen-base and \texttt{local-eot} GSM8K cells ($25/26/26$ vs.\ $30/30/30$) come from sanitized full-test JSONLs (reconciling a 1-item base diff vs.\ an earlier pilot); dialogue columns and other arms are historical summaries (raw logs unavailable).}
\label{tab:eot_gsm}
\scriptsize
\setlength{\tabcolsep}{1.8pt}
\begin{tabular*}{\linewidth}{@{\extracolsep{\fill}}lcrrrrr@{}}
\toprule
 & & \multicolumn{2}{c}{Dialogue ($W{=}256$)} & \multicolumn{3}{c}{GSM8K ($n{=}32$)} \\
\cmidrule(lr){3-4}\cmidrule(lr){5-7}
Arm (9B, seed 2027) & Head & Match & EOS & First & Final & Nat.\ EOS \\
\midrule
Frozen base & --- & --- & --- & 25/32 & 26/32 & 26/32 \\
\texttt{full} & on & 2/32 & 0/32 & 29/32 & 29/32 & 30/32 \\
\texttt{local} & on & \key{32/32} & 0/32 & 28/32 & 28/32 & 29/32 \\
\texttt{local-frozen} & off & \key{32/32} & 0/32 & \key{30/32} & \key{30/32} & \key{30/32} \\
\texttt{local-eot} & on & \key{32/32} & \key{32/32} & \key{30/32} & \key{30/32} & \key{30/32} \\
\texttt{local-frozen-eot} & off & \key{32/32} & \key{32/32} & 29/32 & 29/32 & 29/32 \\
\bottomrule
\end{tabular*}
\end{table}

\paragraph{Termination preservation and full-GSM8K validation ($n{=}1{,}319$).}
Crossing output-head LoRA and \texttt{-eot} supervision on \texttt{2027\_local} (Table~\ref{tab:eot_gsm}) shows that \texttt{-eot} lifts short-turn EOS from $0/32{\to}32/32$ while preserving $32/32$ swaps and GSM8K accuracy. Evaluating \texttt{2027\_local-eot} against frozen base across the \textbf{entire GSM8K test set ($n{=}1{,}319$, Figure~\ref{fig:extrap}c)} confirms \textbf{natural-EOS stopping recovery}: $1{,}198/1{,}319$ ($90.83\%$) vs.\ $1{,}165/1{,}319$ ($88.32\%$, $+2.50$\,pp, 95\% CI $[+1.04,+3.96]$, $65$ wins vs.\ $32$ losses, exact McNemar $p{=}0.00105$). Excluding the 112 previously inspected items (\texttt{\#1--112}), natural EOS remains significantly higher on the \textbf{held-out $n{=}1{,}207$ split} ($1{,}095$ vs.\ $1{,}069$, $+2.15$\,pp, $p{=}0.0067$), while final-answer ($1{,}073$ vs.\ $1{,}056$, $+1.41$\,pp, $p{=}0.104$) and first-answer ($1{,}049$ vs.\ $1{,}036$, $p{=}0.208$) differences are not significant. Moreover, on the $1{,}133$ items where both terminate naturally (descriptive), final accuracy is nearly identical ($1{,}100$ vs.\ $1{,}099$, $11$ vs.\ $10$, $p{=}1.0$). We therefore treat the full-test final-answer lift ($1{,}176/1{,}319$ [$89.16\%$] vs.\ $1{,}151/1{,}319$ [$87.26\%$], $+1.90$\,pp, 95\% CI $[+0.35,+3.44]$, $p{=}0.0211$; first $1{,}151$ vs.\ $1{,}130$, $p{=}0.048$; raw completions unarchived) as a secondary observation consistent with improved stopping rather than superior arithmetic.

\section{Related Work, Limitations, and Conclusion}
\label{sec:conclusion}
\paragraph{Related work and boundary with concurrent studies.}
Our study connects shortcut learning and gradient starvation~\citep{shortcut,starvation} to recall and copying limits in linear/SSM hybrids~\citep{zoology,jelassi2024repeat,dao2024mamba2,gdn,olmohybrid,granite4,falconh1}. Concurrently, \citet{afendulev2026} probe pretrained hybrids at inference time without training interventions, while \citet{lee2026} propose an attention-restricting auxiliary objective for pathway balance; we instead isolate training-time spoiling via matched-init, same-data-order contrasts and swaps (\S\ref{sec:causal}), dissect GDN gradient collapse, $3{\times}3$ compatibility, and \texttt{in\_proj\_qkv} sufficiency (\S\ref{sec:mech}), report an archived free-gen/KV pilot (\S\ref{sec:free}), and audit GSM8K stopping (\S\ref{sec:transfer}).

\paragraph{Limitations.}
Four boundaries remain: (i) matched-init $\pi$-sweep, extended-budget, gradient/linear probe, and subset ablations ran on Qwen3.5-9B (single seed for \texttt{W1}/\texttt{W4}); (ii) \texttt{in\_proj\_qkv} necessity, Q/K/V separation, and deterministic-interleaving $\pi{=}0.50$ controls remain open; (iii) external cross-family runs used heterogeneous recipes with PIN/full-code regressions; and (iv) finite matrices remain interference-limited on dense multi-key retrieval (\emph{Four keys 4K}), so recurrence complements rather than replaces KV retrieval.

\paragraph{Conclusion.}
Under matched init and data order on frozen-attention Qwen3.5-9B, full-attention adaptation collapses answer-CE gradients into recurrence by $>3{,}500\times$ ($0/32$ under $W{=}256$), while local-window adaptation awakens swappable recall ($32/32$); \texttt{in\_proj\_qkv} alone ($4.72\text{M}$, $0.052\%$) suffices on the tested seed as exploratory late-layer FP16 dual-ridge decodability rises ($10.94\%{\to}26.56\%$). Recall transfers zero-shot up to $3{,}000$ tokens and across GDN/Mamba-2 families (regressions disclosed), while the EOT-trained dialogue adapter lifts full-GSM8K stopping ($+2.50$\,pp natural EOS, $p{=}0.00105$) and preserves observed accuracy.

\clearpage
\section*{Impact Statement}
This paper studies internal memory pathways in hybrid recurrent--attention language models via controlled training, gradient diagnostics, and state-transplantation experiments. Clarifying how attention and recurrence compete can inform more memory-efficient training and bounded-memory inference. However, strengthening factual retention inside fixed-size recurrent state matrices also introduces privacy and unintended persistent-retention risks: sensitive or personally identifiable user information written early in a conversation can remain encoded and recoverable inside recurrent states even after token-level KV eviction or sliding-window truncation. Practical deployments that enhance recurrent memory should therefore pair it with explicit state-reset boundaries, retention policies, and access controls for sensitive sessions.

\section*{AI Disclosure Statement}
Generative AI tools were used substantively during this work for experimental and evaluation scripting, automated numerical verification and statistical auditing against available primary logs, scientific figure generation, and LaTeX drafting and revision. The authors directed the experimental design, GPU executions, and methodological revisions, reviewed the automated verification checks covering the sanitized primary records alongside the disclosed limitations of historical archived summaries, and take responsibility for all final scientific claims.

\bibliography{references}
\bibliographystyle{icml2027}

\clearpage
\appendix
\section{Complete Mechanistic Dissection Data and Protocols}
\label{app:mech_protocols}

\paragraph{W1-A: CE-only gradient collapse and layerwise concentration.}
Both \texttt{full} ($\pi{=}0$) and \texttt{local} ($\pi{=}1.0$, $W{=}256$) arms were trained on Qwen3.5-9B from identical initialization (seed~2027), frozen vocabulary head, EOT supervision, and all $14{,}181{,}888$ GDN trainable parameters (LoRA rank~16 on all five GDN projections + $1{,}536$ scalar decay parameters \texttt{A\_log}, \texttt{dt\_bias}) for 180 optimizer steps. At 10 probe steps (\texttt{step} $\in\{1,5,10,20,30,60,90,120,150,180\}$, microbatch $k{=}0$, distinct examples per step), we evaluated single-microbatch answer-CE GDN gradients under both $W{=}\text{None}$ ($g_{\mathrm{full}}$) and $W{=}256$ ($g_{\mathrm{local}}$) at the arm's current weights before applying the optimizer step (Table~\ref{tab:grad_app}). Note that \emph{Tot.} is the 4-microbatch accumulated CE+KL gradient norm (not directly comparable to the 1-microbatch CE probe), and step~30 of \texttt{full} exhibits an early-band counterfactual outlier ($\|g_{\mathrm{local}}\|_2{=}138.77$, early band $138.75$). End-of-training evaluation ($n{=}32$ pairs) gave \texttt{full}: $0/32$ both intact, $2/32$ coincidental donor matches ($0/32$ genuine switches; candidate~0 predicted on all 32 pairs), $2/32$ sham, $0/32$ \texttt{prefix\_correct}, $17/32$ EOS under $W{=}256$ ($32/32$ intact, $0/32$ swap under $W{=}\text{None}$); \texttt{local}: $32/32$ both intact, $32/32$ genuine switches, $32/32$ sham, $3/32$ zero-state, $26/32$ \texttt{prefix\_correct}, $32/32$ EOS under $W{=}256$ ($32/32$ intact, $0/32$ swap under $W{=}\text{None}$).

Grouping the 24 GDN layers (skipping the 8 GQA attention layers) into three exact 8-layer bands---\textbf{early 0--9} (\texttt{0,1,2,4,5,6,8,9}), \textbf{middle 10--20} (\texttt{10,12,13,14,16,17,18,20}), and \textbf{late 21--30} (\texttt{21,22,24,25,26,28,29,30})---shows a clear depth contrast: along \texttt{full}, counterfactual $\|g_{\mathrm{local}}\|_2$ stays in early/middle layers (step~180: early $1.817$, mid $2.466$, late $0.497$, peak L16), whereas along \texttt{local}, the late band leads in \textbf{5 of 6 checkpoints from step 30 onward} (step~30: $0.355/0.450/\mathbf{0.772}$, peak L28; step~60: $0.021/0.042/\mathbf{0.066}$, peak L26; step~90: $0.040/0.114/\mathbf{0.177}$, peak L26; step~120: $0.699/1.773/\mathbf{1.992}$, peak L28; step~150 exception: middle $\mathbf{2.188}$ slightly exceeds late $2.013$, peak L18; step~180: $0.096/0.283/\mathbf{0.391}$, peak L28).

\begin{table}[ht]
\centering
\caption{\textbf{Full 10-checkpoint CE-only GDN gradient probe (\texttt{w1\_grad}, Qwen3.5-9B, seed~2027, $14.18\text{M}$ GDN params).} Single-microbatch ($k{=}0$) answer-CE gradients $g_f$ ($W{=}\text{None}$) and $g_l$ ($W{=}256$) at current weights; \emph{Ratio} $= \|g_l\|_2/\|g_f\|_2$; \emph{Tot.} is the 4-microbatch CE+KL step norm.}
\label{tab:grad_app}
\scriptsize
\setlength{\tabcolsep}{1.5pt}
\begin{tabular*}{\linewidth}{@{\extracolsep{\fill}}lrrrrrrr@{}}
\toprule
Arm/Step & $\mathrm{CE}_f$ & $\mathrm{CE}_l$ & $\|g_f\|_2$ & $\|g_l\|_2$ & Ratio & $\cos$ & Tot. \\
\midrule
\texttt{full}/1 & 0.7447 & 2.0889 & 2.4924 & 2.9538 & 1.19$\times$ & $+0.300$ & 2.09 \\
\texttt{full}/5 & 0.6443 & 2.0207 & 3.0467 & 3.7288 & 1.22$\times$ & $+0.209$ & 2.35 \\
\texttt{full}/10 & 0.0699 & 1.3167 & 1.4252 & 4.5000 & 3.16$\times$ & $+0.053$ & 1.84 \\
\texttt{full}/20 & 0.0328 & 1.4330 & 1.1971 & 5.8805 & 4.91$\times$ & $+0.103$ & 3.03 \\
\texttt{full}/30 & 0.0029 & 0.8680 & 0.0814 & 138.77 & 1,705$\times$ & $+0.126$ & 1.37 \\
\texttt{full}/60 & 0.0001 & 0.7324 & 0.0025 & 2.3639 & 952$\times$ & $-0.084$ & 2.48 \\
\texttt{full}/90 & 0.0002 & 0.9922 & 0.0032 & 2.4639 & 769$\times$ & $-0.049$ & 0.57 \\
\texttt{full}/120 & 0.0001 & 0.8590 & 0.0025 & 2.4646 & 970$\times$ & $-0.143$ & 0.96 \\
\texttt{full}/150 & 0.0001 & 0.9443 & 0.0011 & 4.1097 & 3,717$\times$ & $-0.102$ & 2.14 \\
\texttt{full}/180 & 0.00003 & 0.7504 & 0.0007 & 3.1032 & \bad{4,377$\times$} & \bad{$-0.166$} & 3.19 \\
\midrule
\texttt{local}/1 & 0.7447 & 2.0889 & 2.4924 & 2.9547 & 1.19$\times$ & $+0.300$ & 12.17 \\
\texttt{local}/5 & 0.7205 & 1.9993 & 3.0314 & 4.1305 & 1.36$\times$ & $+0.148$ & 3.97 \\
\texttt{local}/10 & 0.2983 & 1.3361 & 2.5288 & 4.2817 & 1.69$\times$ & $+0.293$ & 3.48 \\
\texttt{local}/20 & 0.0284 & 0.8624 & 1.4298 & 1.7728 & 1.24$\times$ & $-0.016$ & 4.07 \\
\texttt{local}/30 & 0.0085 & 0.5028 & 0.2120 & 0.9619 & 4.54$\times$ & $+0.070$ & 1.38 \\
\texttt{local}/60 & 0.0027 & 0.3652 & 0.1543 & 0.0808 & 0.52$\times$ & $+0.044$ & 1.01 \\
\texttt{local}/90 & 0.0009 & 0.3843 & 0.0387 & 0.2147 & 5.54$\times$ & $+0.021$ & 0.25 \\
\texttt{local}/120 & 0.0009 & 0.1440 & 0.0583 & 2.7573 & 47.3$\times$ & $+0.098$ & 1.83 \\
\texttt{local}/150 & 0.0011 & 0.0278 & 0.0405 & 3.0526 & 75.3$\times$ & $+0.220$ & 2.50 \\
\texttt{local}/180 & 0.0003 & 0.0042 & 0.0091 & 0.4922 & 53.8$\times$ & $+0.121$ & 1.98 \\
\bottomrule
\end{tabular*}
\end{table}

\paragraph{W1-B: Exploratory full-dimensional dual-ridge probe protocol.}
Using \texttt{base}, \texttt{2027\_full\_frozen\_eot} (from \texttt{W1-A}), and the saved \texttt{2027\_local-frozen-eot} checkpoint, we built $192$ independent 600-token dialogues spanning all 16 held-out confirmation codes ($8$ train + $4$ test per code; $n_{\mathrm{train}}{=}128$, $n_{\mathrm{test}}{=}64$; random 300-token neutral suffixes; prefilled under $W{=}256$). The original cluster \texttt{W1-B} run used the historical saved checkpoint \texttt{2027\_local-frozen-eot.pt}; the standalone release runner defaults to the freshly trained \texttt{W1-A} output (\texttt{2027\_local\_frozen\_eot.pt}) and exposes \texttt{--local-ckpt} to select either checkpoint explicitly. For each 8-layer GDN band (early: 0--9; mid: 10--20; late: 21--30), full GDN state tensors were cast to \textbf{FP16} on CPU, stacked to FP32, centered by the training mean $\mu$, and used to form the dual Gram matrix $K_{ij}{=}\langle S_i{-}\mu, S_j{-}\mu\rangle/D$ (plus their equal-weight average for \emph{All}). Solving $(K_{\mathrm{tr}}{+}\lambda I)\alpha{=}Y_{\mathrm{tr}}$ in closed form for one-hot 16-way targets, the script evaluated $\lambda{\in}\{10^{-4},10^{-3},10^{-2},10^{-1},1.0\}$ on the test set and recorded only the maximum accuracy per band without saving per-example predictions. Because of test-set $\lambda$-selection and missing per-example pairing (exact paired McNemar for $17/64$ vs.\ $7/64$ spans $p{\in}[0.002,0.064]$), we treat these numbers strictly as an exploratory diagnostic rather than a formal significance test between checkpoints.

\paragraph{W2: Extended-budget and schedule-sensitivity trajectories.}
Table~\ref{tab:budget_app} reports complete checkpoint curves for \texttt{w2\_budget} (output head on, decay on, warmup 18 steps, cosine schedule stretched over \texttt{total\_steps}). Stretching \texttt{total\_steps} changes total updates, full-attention exposures, AdamW moments, and LR decay simultaneously (for example, keeping LR higher at steps 90--180 of a 360-step run than in a 180-step run, consistent with \texttt{2028} at $\pi{=}0.50$ awakening by step 180 here despite failing at 180 steps in Table~\ref{tab:pi_sweep_app}). Exact exposure proxies $T_{\mathrm{eff}}{=}\text{Loc.}/4$ are reported to two decimals.

\begin{table}[ht]
\centering
\caption{\textbf{Extended-budget and schedule-sensitivity curves (\texttt{w2\_budget}, Qwen3.5-9B).} \emph{Loc./Tot.}: local vs.\ total microbatches ($T_{\mathrm{eff}}{=}\text{Loc.}/4$, exact). Intermediate checkpoints use $n{=}16$ pairs; final checkpoints use $n{=}32$. Under $W{=}\text{None}$, all checkpoints achieve $100\%$ intact and $0\%$ donor matches.}
\label{tab:budget_app}
\scriptsize
\setlength{\tabcolsep}{2.0pt}
\begin{tabular*}{\linewidth}{@{\extracolsep{\fill}}lrrrrrrr@{}}
\toprule
Run ($\pi$, steps) & Step & Loc./Tot. & $T_{\mathrm{eff}}$ & Both & Match & Sham & Zero \\
\midrule
\texttt{2027} (.25, 720) & 180 & 163/720 & 40.75 & 0/16 & 3/16 & 1/16 & 0/16 \\
 & 360 & 344/1440 & 86.00 & \key{16/16} & \key{16/16} & 16/16 & 1/16 \\
 & 540 & 528/2160 & 132.00 & \key{16/16} & \key{16/16} & 16/16 & 2/16 \\
 & 720 & 714/2880 & 178.50 & \key{32/32} & \key{32/32} & 32/32 & 3/32 \\
\midrule
\texttt{2027} (.50, 360) & 180 & 357/720 & 89.25 & 0/16 & 1/16 & 1/16 & 0/16 \\
 & 270 & 552/1080 & 138.00 & 0/16 & 1/16 & 4/16 & 1/16 \\
 & 360 & 718/1440 & 179.50 & \bad{0/32} & \bad{3/32} & 3/32 & 2/32 \\
\midrule
\texttt{2028} (.50, 360) & 180 & 356/720 & 89.00 & \key{16/16} & \key{16/16} & 16/16 & 0/16 \\
 & 270 & 538/1080 & 134.50 & \key{16/16} & \key{16/16} & 16/16 & 0/16 \\
 & 360 & 714/1440 & 178.50 & \key{32/32} & \key{32/32} & 32/32 & 1/32 \\
\bottomrule
\end{tabular*}
\end{table}

\paragraph{W4: Six GDN parameter-subset ablations.}
Table~\ref{tab:subspace_app} summarizes all six GDN parameter-subset arms (noting \texttt{proj\_only} is the union of the four individual projection modules) plus the full-GDN \texttt{w1\_grad} references on seed~2027 ($n{=}32$ pairs, frozen output head, EOT supervision).

\begin{table}[ht]
\centering
\caption{\textbf{Six GDN parameter-subset ablations on Qwen3.5-9B (seed~2027, $\pi{=}1.0$, head frozen, EOT on, $n{=}32$ pairs).} Under $W{=}\text{None}$, all arms reach $32/32$ intact and $0/32$ donor matches. Logged $W{=}256$ \texttt{prefix\_correct}: \texttt{qkv\_only} $24/32$, \texttt{proj\_only} $31/32$, \texttt{all\_gdn (local)} $26/32$, all others $0/32$.}
\label{tab:subspace_app}
\scriptsize
\setlength{\tabcolsep}{1.9pt}
\begin{tabular*}{\linewidth}{@{\extracolsep{\fill}}lrrrrrrr@{}}
\toprule
Subset Arm & Params & Both & Match & Sham & Zero & EOS$_{256}$ & EOS$_{\text{full}}$ \\
\midrule
\texttt{decay\_only} & 1,536 & 0/32 & 2/32 & 2/32 & 2/32 & 0/32 & 0/32 \\
\texttt{out\_only} & 3.15M & 0/32 & 1/32 & 3/32 & 0/32 & 32/32 & 29/32 \\
\texttt{gate\_ab\_only} & 3.17M & 0/32 & 2/32 & 2/32 & 2/32 & 6/32 & 11/32 \\
\texttt{gate\_z\_only} & 3.15M & 0/32 & 3/32 & 0/32 & 1/32 & 32/32 & 13/32 \\
\texttt{qkv\_only} & 4.72M & \key{32/32} & \key{32/32} & \key{32/32} & 2/32 & 32/32 & 29/32 \\
\texttt{proj\_only} & 14.18M & \key{32/32} & \key{32/32} & \key{32/32} & 2/32 & 32/32 & 30/32 \\
\midrule
\texttt{all\_gdn} (\texttt{local}) & 14.18M & \key{32/32} & \key{32/32} & \key{32/32} & 3/32 & 32/32 & 32/32 \\
\texttt{all\_gdn} (\texttt{full}) & 14.18M & 0/32 & 2/32 & 2/32 & 2/32 & 17/32 & 32/32 \\
\bottomrule
\end{tabular*}
\end{table}

\section{Complete 17-Run $\pi$-Sweep and Long-Dialogue Controls}
\label{app:phase_and_scale}
Table~\ref{tab:pi_sweep_app} gives the per-seed breakdown of all $17$ fixed-budget runs plotted in Figure~\ref{fig:causal_phase}b, and Table~\ref{tab:dialogue_app} summarizes the historical 4B/9B $L{=}2{,}400$ dialogue controls.

\begin{table}[ht]
\centering
\caption{\textbf{Per-seed breakdown of all 17 fixed-budget runs (180 steps, $W{=}256$, $n{=}32$ pairs, Qwen3.5-9B).} Under $W{=}\text{None}$, every run reaches $32/32$ intact and $0$--$1/32$ donor matches. All 13 runs at $\pi{\in}\{0.25,0.50,0.65,0.85\}$ are verified from sanitized JSONLs (note \texttt{2030} at $\pi{=}0.65$ has $0/32$ \texttt{prefix\_correct}); $\pi{\in}\{0.00,1.00\}$ endpoints are historical archived summaries (raw logs unavailable).}
\label{tab:pi_sweep_app}
\scriptsize
\setlength{\tabcolsep}{3.5pt}
\begin{tabular*}{\linewidth}{@{\extracolsep{\fill}}ccrrr@{}}
\toprule
$\pi$ (Awak.) & Seed & Both & Match$\to b$ & Sham$\to a$ \\
\midrule
0.00 (0/2) & 2027 & 0/32 & 2/32 & 2/32 \\
 & 2028 & 0/32 & 2/32 & 2/32 \\
\midrule
0.25 (0/3) & 2027 & 0/32 & 0/32 & 1/32 \\
 & 2028 & 0/32 & 1/32 & 1/32 \\
 & 2029 & 0/32 & 2/32 & 1/32 \\
\midrule
0.50 (1/3) & 2027 & 0/32 & 3/32 & 3/32 \\
 & 2028 & 1/32 & 4/32 & 3/32 \\
 & 2029 & \key{32/32} & \key{32/32} & 32/32 \\
\midrule
0.65 (3/4) & 2027 & 1/32 & 3/32 & 3/32 \\
 & 2028 & \key{32/32} & \key{32/32} & 32/32 \\
 & 2029 & \key{32/32} & \key{32/32} & 32/32 \\
 & 2030 & \key{25/32} & \key{29/32} & 30/32 \\
\midrule
0.85 (3/3) & 2027 & \key{32/32} & \key{32/32} & 32/32 \\
 & 2028 & \key{32/32} & \key{32/32} & 32/32 \\
 & 2029 & \key{32/32} & \key{32/32} & 32/32 \\
\midrule
1.00 (2/2) & 2027 & \key{32/32} & \key{32/32} & 32/32 \\
 & 2028 & \key{32/32} & \key{32/32} & 32/32 \\
\bottomrule
\end{tabular*}
\end{table}

\begin{table}[ht]
\centering
\caption{\textbf{Historical 4B and 9B long-dialogue controls ($L{=}2{,}400$, $n{=}24$ calls, LoRA rank~16).} Entries report correct code / street choices. Reset zeroes recurrent matrices and convolution buffers while retaining local KV. Equal-student-forward two-pass uses 90 optimizer steps vs.\ 180 steps for sampled ($\pi{=}0.65$), so teacher forwards, data exposure, and optimizer updates differ. The 8-layer attention-only reach $8(256{-}1){=}2{,}040$ tokens is strictly exceeded by the early confirmation code; the later corrected street need not exceed $2{,}040$ tokens.}
\label{tab:dialogue_app}
\scriptsize
\begin{tabular*}{\linewidth}{@{\extracolsep{\fill}}llrr@{}}
\toprule
Scale & Training & Intact & Reset \\
\midrule
4B & Sampled ($\pi{=}0.65$, 180 steps) & 24 / 20 & 0 / 3 \\
 & Two-pass, equal student fwds (90 steps) & 21 / 19 & 0 / 4 \\
 & Two-pass, double student fwds (180 steps) & 24 / 22 & 2 / 3 \\
9B & Frozen base & 2 / 4 & 1 / 1 \\
 & Sampled ($\pi{=}0.65$, 180 steps) & 24 / 20 & 1 / 4 \\
\bottomrule
\end{tabular*}
\end{table}

\section{GSM8K Audit, Checkpoint Families, and Provenance}
\label{app:repro}

\paragraph{Complete GSM8K truncation audit and paired sensitivity breakdown.}
On the audited 80 GSM8K items under the multi-task adapter, final-answer scores fell from $72{\to}40$ (4B) and $70{\to}55$ (9B), with $80/80$ adapted completions hitting the 512-token cap on both scales (vs.\ $5/80$ and $9/80$ frozen). Extracting the first complete \texttt{\#\#\#\#} answer recovers $71/80$ (4B) and $76/80$ (9B), showing $49/56$ regressions ($30/35$ on 4B, $19/21$ on 9B) were looping/truncation failures. On the full GSM8K test set ($n{=}1{,}319$, greedy decoding, max 512 tokens, matching chat template; raw completion text not archived in the full-test JSONLs), \texttt{2027\_local-eot} vs.\ frozen base yields:
\emph{full ($n{=}1{,}319$)} natural EOS $1{,}198$ vs.\ $1{,}165$ ($65$ wins, $32$ losses, exact McNemar $p{=}0.00105$), final $1{,}176$ vs.\ $1{,}151$ ($67$ vs.\ $42$, $p{=}0.0211$, $+1.90$\,pp, 95\% CI $[+0.35,+3.44]$), first $1{,}151$ vs.\ $1{,}130$ ($62$ vs.\ $41$, $p{=}0.0482$);
\emph{held-out ($n{=}1{,}207$, excl.\ \#1--112)} natural EOS $1{,}095$ vs.\ $1{,}069$ ($p{=}0.0067$), final $1{,}073$ vs.\ $1{,}056$ ($p{=}0.1038$), first $1{,}049$ vs.\ $1{,}036$ ($p{=}0.2082$);
\emph{descriptive both-EOS subset ($n{=}1{,}133$)} final $1{,}100$ vs.\ $1{,}099$ ($11$ vs.\ $10$, $p{=}1.0$).

\paragraph{Three checkpoint families, ranks, and compute timings.}
We never mix checkpoints across three distinct experimental suites:
(1) \emph{Matched-initialization causal \& mechanistic suite} (Tables~\ref{tab:same_init}, \ref{tab:cross_probe}, \ref{tab:free_conflict}, \ref{tab:crosstask}, \ref{tab:eot_gsm}, \ref{tab:grad_app}--\ref{tab:pi_sweep_app}; Figures~\ref{fig:causal_phase}--\ref{fig:extrap}): Qwen3.5-9B in BF16 on one NVIDIA H200 with SDPA, AdamW ($\mathrm{lr}{=}2{\times}10^{-4}$, $\beta{=}(0.9,0.95)$, weight decay $0.01$, cosine schedule with 18 warmup steps), 180 optimizer steps (360/720 in \texttt{w2\_budget}), gradient accumulation 4 (batch size 8), \textbf{LoRA rank~16} on GDN projections + scalar decay ($18.2\text{M}$ params with head, $14.18\text{M}$ head frozen, $4.72\text{M}$ for \texttt{qkv\_only}), and teacher-KL regularization. Standard 180-step sweep training takes $6.1$--$6.7$\,min; \texttt{W1-A} training with 10-step gradient probes takes $\approx 8.1$\,min ($486$--$492$\,s), and $21.6$--$21.9$\,min ($1{,}297$--$1{,}313$\,s) including full evaluation.
(2) \emph{Cross-family behavioral suite} (Table~\ref{tab:cross_family}, Table~\ref{tab:dialogue_app}): frozen attention (\texttt{n\_attn\_trainable=0}); historical Qwen3.5-4B/9B dialogue scripts use \textbf{LoRA rank~16} ($18.2\text{M}$ on 9B, 180 steps), whereas external families use \textbf{LoRA rank~32} on recurrent layers with output head trained (Olmo-Hybrid-7B: $41.7\text{M}$ params, 260 steps; Granite-4.0-H-Micro: $22.5\text{M}$, 300 steps; Falcon-H1-3B: $20.6\text{M}$, 300 steps), $\approx 70/30$ dialogue+synthetic training mix, normalized substring matching, $\ge 320$-token shared suffixes, and WikiText-103 test perplexity (six 1,024-token segments).
(3) \emph{Multi-task capacity audit suite} (Table~\ref{tab:transfer} and 80-item GSM8K audit): Qwen3.5-4B/9B, \textbf{LoRA rank~32} ($30.5\text{M}$ on 4B, $36.4\text{M}$ on 9B; $\mathrm{lr}{=}1.5{\times}10^{-4}$ / $1.2{\times}10^{-4}$), 320 updates (4 episodes/update, max $5{,}800$ tokens, longest episode $5{,}735$, $\pi{=}0.65$), forward-KL weight $0.5$ every other update.

\paragraph{Archive provenance transparency.}
The accompanying verification release bundles sanitized primary JSON/JSONL records under \texttt{sanitized\_results/} covering all ten groups checked by \texttt{verify\_paper\_numbers.py --strict} (non-\texttt{assert} checks): Tables~\ref{tab:cross_probe} (all 39 cells), \ref{tab:crosstask} (all 60 cells + strict joint rates), \ref{tab:cross_family} (external-family recall, resets, swaps, WikiText-103 PPL, and regressions), \ref{tab:transfer} (all 84 displayed cells), \ref{tab:grad_app} (all 140 cells + band norms/ratios), \ref{tab:budget_app} (all 10 rows), \ref{tab:subspace_app} (all 8 rows + \texttt{prefix\_correct}), $13/17$ runs of Table~\ref{tab:pi_sweep_app}, the \texttt{mixed256} rows of Table~\ref{tab:same_init}, the six independently recoverable GSM8K cells of Table~\ref{tab:eot_gsm} ($25/26/26$ frozen vs.\ $30/30/30$ \texttt{local-eot} from the unified full-test JSONLs), full GSM8K ($n{=}1{,}319$, held-out $n{=}1{,}207$, both-EOS $n{=}1{,}133$, and exact McNemar $p$-values), and all 320 raw 4B/9B GSM8K completions (both frozen and adapted independently rescored) establishing the $49/56$ truncation-loop audit. By contrast, two non-bundled provenance categories remain: (i) existing H100 console logs for Table~\ref{tab:dialogue_app} and the historical Qwen3.5-9B rescue row of Table~\ref{tab:cross_family} are \textbf{excluded from the public sanitized release} (due to unredacted cluster logs); and (ii) standalone records from the earliest cluster paired-experiment archive (non-\texttt{mixed256} arms in Table~\ref{tab:same_init}, the 30-pair free-generation/KV-conflict pilot in Table~\ref{tab:free_conflict}, the dialogue columns and four non-\texttt{base}/non-\texttt{local-eot} GSM8K arms in Table~\ref{tab:eot_gsm}, and the $\pi{\in}\{0,1\}$ endpoints in Table~\ref{tab:pi_sweep_app}) are \textbf{historical archived summaries whose raw logs are unavailable}; \texttt{W1-A} (\S\ref{sec:mech}) independently replicates the \texttt{full} vs.\ \texttt{local} behavioral contrast under frozen-head, EOT-supervised training.

\end{document}